\documentclass[conference]{IEEEtran}
\usepackage{times} 
\usepackage[numbers]{natbib}
\usepackage{multicol}
\usepackage{amsmath,amssymb,mathtools} 
\usepackage{bm}  
\usepackage{graphicx}
\usepackage{algorithm}
\usepackage{algpseudocode}
\usepackage[bookmarks=true]{hyperref}
\usepackage{float}   
\usepackage{flafter}

\algrenewcommand\algorithmicrequire{\textbf{Input:}}

\newcommand{\Amat}{\bm{\mathcal{A}}}
\newcommand{\Mmat}{\bm{\mathcal{M}}}
\newcommand{\SP}{{\scriptscriptstyle\mathrm{SP}}}

\begin{document}

\title{Learning Feedforward Actions 
with Flow Matching for Remote Magnetic Levitation}

\author{\IEEEauthorblockN{Cristiano Sartini\IEEEauthorrefmark{1}\IEEEauthorrefmark{2},
Hao Ma\IEEEauthorrefmark{1}\IEEEauthorrefmark{3},
Denis von Arx\IEEEauthorrefmark{2},
Quentin Boehler\IEEEauthorrefmark{4},\\
Michael Muehlebach\IEEEauthorrefmark{5},
Bradley J. Nelson\IEEEauthorrefmark{2},
Jasan Zughaibi\IEEEauthorrefmark{2}}
\IEEEauthorblockA{\IEEEauthorrefmark{1}These authors contributed equally to this work}
\IEEEauthorblockA{\IEEEauthorrefmark{2}Multi-Scale Robotics Lab, ETH Z\"urich, 8092 Z\"urich, Switzerland}
\IEEEauthorblockA{\IEEEauthorrefmark{3}The University of Hong Kong, Hong Kong}
\IEEEauthorblockA{\IEEEauthorrefmark{4}Medical Robotics Lab, ETH Z\"urich, 8092 Z\"urich, Switzerland}
\IEEEauthorblockA{\IEEEauthorrefmark{5}Vienna University of Economics and Business, Vienna, Austria}
\IEEEauthorblockA{Email: cristiano.sartini1@gmail.com, haomah@ethz.ch, dvarx@outlook.com, qboehler@ethz.ch,\\michael.muehlebach@wu.ac.at, bnelson@ethz.ch, zjasan@ethz.ch}}

\maketitle

\begin{abstract}
Iterative learning control (ILC) enables precise tracking but requires
repeated training trials for each reference.
We propose multi-marginal flow matching (FM) trained on ILC correction
sequences to generalize feedforward across references.
The framework supports reference-based initialization and encodes
the progression of ILC corrections in the transport, enabling
predictions at selected intermediate learning stages.
In preliminary 6-DoF magnetic levitation experiments at up to 0.5\,m/s, generated
feedforward lowers mean position tracking RMSE from 3.8 to 1.1\,mm
on test trajectories relative to feedback alone.
FM reduces the horizontal-force prediction RMSE by 37\% relative to an equivalent nonlinear
regression with the same U-Net structure as in FM.
Full-trajectory inference averages 3.4\,ms, supporting real-time feedforward generation.
\end{abstract}

\IEEEpeerreviewmaketitle

\section{Introduction}
\label{sec:intro}

Iterative learning control (ILC) is an established method for improving
tracking accuracy in repetitive tasks~\cite{bristow2006survey}. By using
data from previous trials, ILC progressively refines a feedforward
correction that compensates for repeatable disturbances and model errors. However, conventional ILC requires multiple trials to learn a feedforward correction for each distinct trajectory, limiting its applicability when references change frequently and experimental trials are costly.
Recent work has explored methods to generalize ILC across references.
Basis-function approaches learn transferable coefficients for functions
of the reference, such as its derivatives~\cite{ickenroth2025automatic},
while Gaussian processes can model position-dependent
coefficients~\cite{poot2024position}.
Convolutional neural networks have also been trained on
reference--correction pairs to learn the mapping from reference
trajectories to ILC feedforward signals~\cite{ma2022learning}.

In this work, we generalize ILC feedforward corrections across
references using flow matching (FM)~\cite{lipman2023flow} within a
unified multi-marginal framework~\cite{rohbeck2025modeling}.
We investigate whether an informative source centered on the reference
improves feedforward prediction accuracy compared with a zero-mean
Gaussian source.
We also examine whether intermediate ILC corrections can improve
generalization by shaping the learned velocity field with information
about how ILC refines its feedforward.

\begin{figure}[t]
    \centering
      \includegraphics[width=\columnwidth, trim=0 14 0 10, clip]{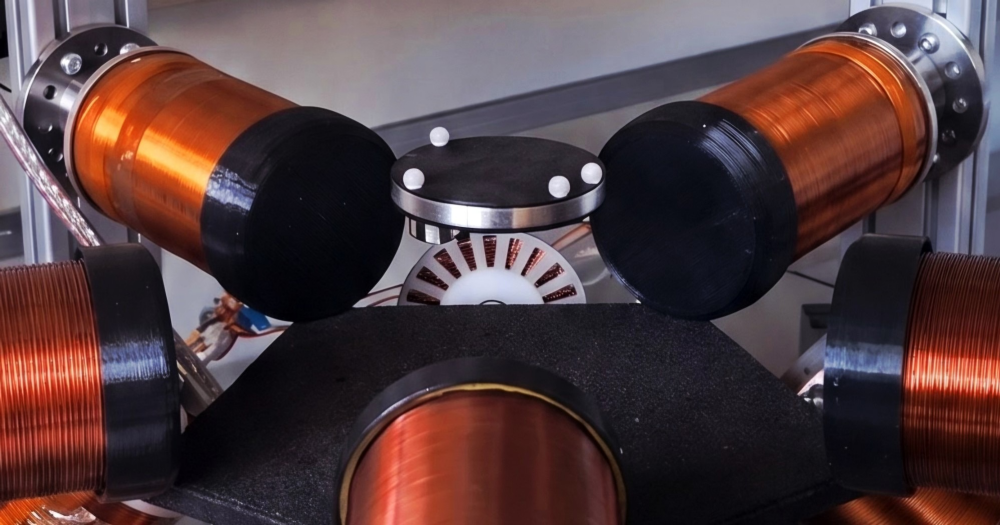}
    \vspace{-7mm}
    \caption{Freely levitating object in the custom eMNS.}
    \label{fig:levitator}
    \vspace{-3mm}
\end{figure}
We demonstrate the framework on 6-DoF magnetic levitation with an electromagnetic navigation system (eMNS; Fig.~\ref{fig:levitator}). Feedback stabilizes the body, but transient lag during fast motion can produce large tracking errors and control inputs that reach coil-current limits. Model uncertainty, including errors in magnetic-field modeling, further constrains feedback gains. These errors are repetitive across executions of the same reference, enabling ILC to learn an anticipatory feedforward correction that reduces lag and compensates for model mismatch.
We test three hypotheses:
\begin{itemize}
  \IEEEsetlabelwidth{H2)}
  \item[H1)] On new reference trajectories, FM-generated feedforward corrections yield
  tracking errors comparable to those obtained after running ILC until
  convergence on each reference.
  \item[H2)] On the same paired dataset and with matched optimization settings, FM predicts the
converged ILC feedforward more accurately than an equivalent nonlinear regression with the same U-Net structure as in FM.
  \item[H3)] Adding ILC corrections as intermediate targets of the transport lowers the prediction RMSE for the converged feedforward generated from the reference trajectory. 
\end{itemize}

\subsection{Related Work}
\label{sec:related}

Generative approaches have been used for observation-conditioned
action synthesis~\cite{chi2023diffusion} and for predicting soft-robot
inputs from desired state transitions~\cite{yang2026flow}.
Generation can start from Gaussian noise or use informative sources
provided by a prior policy~\cite{chen2024behavioral} or recent action
histories~\cite{jia2026action}.
In our reference-based variant, source and target represent different physical quantities: desired motion and corrective wrench.
From an application perspective, prior work in electromagnetic navigation has combined stabilizing feedback with ILC for accurate tracking \cite{zughaibi2025dynamic} and swing-up \cite{sydora2026swingup} of a magnetically actuated pendulum.
Recently, Magflow demonstrated magnetic levitation with neural
controllers trained in simulation~\cite{hartmann2025magflow}.
Our training data are instead collected directly from the physical
system through ILC trials.

\section{Experimental Platform}
\label{sec:platform}

Experiments use a custom 13-coil eMNS for 6-DoF remote magnetic levitation,
with a workspace diameter of 35\,cm.
A motion-capture system measures the levitator's pose at 1\,kHz.
Following the cascaded architecture of~\cite{singh2026remote}, a feedback
controller stabilizes the body by commanding a wrench
$\bm w=[\bm\tau^\top\;\mathbf f^\top]^\top$, treating translational
and rotational dynamics as decoupled: the force $\mathbf f$ is computed
by a linear quadratic regulator (LQR), while the torque $\bm\tau$ is
computed by a quaternion-based proportional-derivative (PD)
law~\cite{wie1989quaternion}.
A control allocation procedure converts the commanded wrench into
coil-current setpoints.
At position $\mathbf p$ and orientation $\bm\phi$, the calibrated
magnetic-field model~\cite{bernardes2026structured,petruska2017model}
yields the linear map
$\bm w=\bm\Lambda(\bm\phi,\mathbf p)\,\mathbf i$.
The current setpoints $\mathbf i_{\SP}$ are then computed by solving
a regularized least-squares allocation problem based on this map,
subject to
$\pm4$\,A coil-current limits~\cite{zughaibi2026electromagnetic}.

\section{Iterative Learning Control}
\label{sec:ilc}

\begin{figure}[t]
  \centering
  \includegraphics[width=\columnwidth, trim=0 13 0 0, clip]{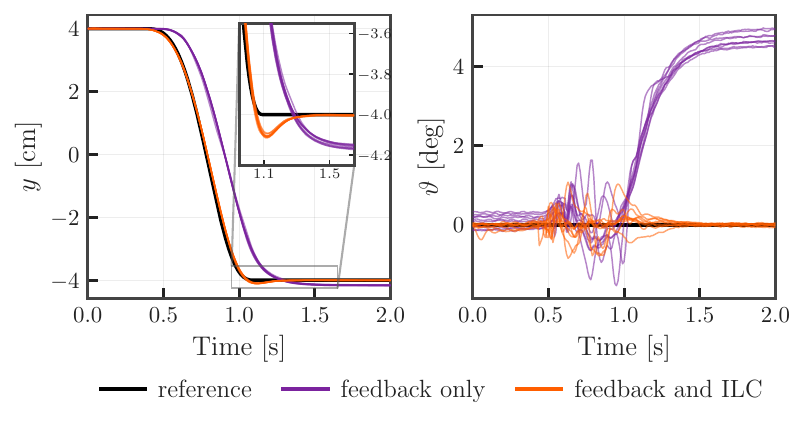}
  \vspace{-7mm}
  \caption{Nine trials on the same reference with feedback only (purple) and
  with the converged ILC correction, $j=5$ (orange). The
  plotted $y$ and pitch $\vartheta$ have the largest translational and
  rotational feedback-only errors. Residual pitch errors with ILC (up to
  1.08\,deg) reflect non-repetitive disturbances.}
  \label{fig:ilc_tracking}
  \vspace{-12pt}
\end{figure}

In our framework, ILC generates the feedforward correction sequences paired with each reference trajectory to train FM. Fig.~\ref{fig:ilc_tracking} illustrates the high repeatability of the tracking error that persists under feedback alone, a property that ILC exploits to refine the feedforward correction over successive trials: across the nine executions of the same point-to-point reference, the axis-averaged tracking RMSE has a mean of 4.8\,mm in position and 1.56\,deg in orientation. The maximum deviations from these means are 0.06\,mm (1.3\%) and 0.11\,deg (7.2\%), respectively. One source of this repeatable error is model mismatch in the wrench allocation. In the allocation model $\bm\Lambda=\Mmat\Amat$, the actuation matrix $\Amat(\mathbf p)$ relies on a truncated multipole expansion and is subject to field calibration errors, while the magnetic interaction matrix $\Mmat(\bm\phi)$ represents each magnet stack as an ideal point dipole~\cite{zughaibi2026expanding}. The allocation can also yield a nonzero wrench residual $\bm\Lambda\,\mathbf i_{\SP}-\bm w\neq\mathbf 0$, and the model assumes that the coil drivers track $\mathbf i_{\SP}$ instantaneously.

We deploy a norm-optimal ILC, which improves tracking performance across iterations using previously measured errors and a model of the system~\cite{bristow2006survey}. We adopt a parallel architecture, in which the learned
correction is added to the wrench commanded by the feedback controllers; these stabilize
the levitator and reject non-repetitive disturbances, while ILC compensates for the
repetitive ones. Consistent with the decoupled feedback design, six independent ILC
schemes, one per pose coordinate $c\in\{x,y,z,\varphi,\vartheta,\psi\}$, correct the
corresponding wrench component; coupling effects are nevertheless mitigated, as they
manifest as repetitive errors. The index $c$ is omitted below. At iteration $j$, the $N$ samples of the
correction, output, and fixed setpoint, sampled at $T_s=10$\,ms, are stacked
into $\mathbf u_j,\mathbf y_j,\mathbf y_{\SP}\in\mathbb R^N$, with tracking error
$\mathbf e_j=\mathbf y_{\SP}-\mathbf y_j$; an iteration thus lasts $NT_s$, spanning
from 4.9 to 9.5\,s in our experiments. In our norm-optimal formulation, $\mathbf{u}_{j+1}$ is chosen by minimizing
\begin{equation}
J_{j+1}=w_e\|\mathbf{e}_{j+1}\|_2^2+w_{\dot{u}}\|\mathbf{D}\mathbf{u}_{j+1}\|_2^2
  +w_{\Delta u}\|\mathbf{u}_{j+1}-\mathbf{u}_j\|_2^2,
\label{eq:ilc_cost}
\end{equation}
whose terms, weighted by $w_e,w_{\dot{u}},w_{\Delta u}>0$, penalize the predicted error,
the variation of the correction within the iteration through the backward-difference
operator $\mathbf{D}$, and its change between iterations. Minimizing \eqref{eq:ilc_cost} is an unconstrained
quadratic optimization problem with a closed-form solution: after each iteration, the
next correction is $\mathbf{u}_{j+1}=\mathbf{Q}\mathbf{u}_j+\mathbf{L}\mathbf{e}_j$, with
$\mathbf{Q},\mathbf{L}\in\mathbb{R}^{N\times N}$ computed offline.
Since ILC requires the same initial
condition at every iteration, each reference is mirrored in time so that the levitator
returns to its initial pose; only the forward part of the reference and of its
correction, spanning $H=N/2$ samples, is retained. In all runs, every pose coordinate error reduction exhibits a plateau at $j=5$, where we stop and regard the correction as converged:
averaged over runs and axes, the RMSE drops to 0.45\,mm and 0.15\,deg
(Fig.~\ref{fig:ilc_tracking}).

\section{Trajectory Design and Sampling}
\label{sec:trajectory}

\begin{figure}[h]
  \centering
  \includegraphics[width=0.6\columnwidth, trim=0 4 0 0, clip]
    {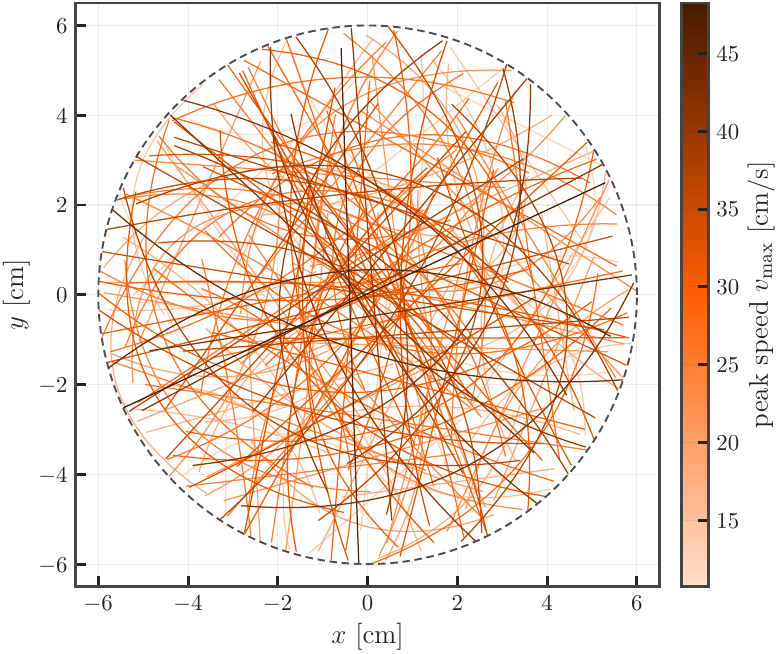}
    \vspace{-2mm}
  \caption{The 200 references in the dataset,
spanning a cylinder of radius 6\,cm at heights from 6.5 to 10\,cm. Each reference is planar at constant
height, and its color encodes the maximum speed along the motion.}
  \label{fig:workspace}
    \vspace{-8pt}
\end{figure}

Collecting each reference--correction sequence requires about three
minutes of ILC trials on the platform. We therefore sample a compact
family of smooth point-to-point trajectories within
workspace constraints.

\subsection{Point-to-Point Motion Task}
\label{sec:task}

The levitator moves from $\mathbf{p}_{\mathrm{init}}$ to
$\mathbf{p}_{\mathrm{target}}$ at constant height $z$ and constant attitude. The
position setpoint is a quadratic B\'ezier curve, which lies within the convex hull of
its three control points: checking these points suffices to keep the whole path within
the workspace. The curve is traversed with a quintic time law $s(t)$, which keeps
velocity and acceleration continuous. For a motion of duration $T$,
\begin{equation}
  \mathbf{p}_{\SP}(t)=\mathbf{p}_{\mathrm{m}}
  +\ell\big(s-\tfrac12\big)\hat{\mathbf{e}}_{\parallel}
  +4\beta\ell s(1-s)\hat{\mathbf{e}}_{\perp},
  \;\; s=s(t/T),
  \label{eq:reference}
\end{equation}
where $\mathbf{p}_{\mathrm{m}}$ and $\ell$ are the midpoint and length of the
chord from $\mathbf{p}_{\mathrm{init}}$ to $\mathbf{p}_{\mathrm{target}}$, and
$\hat{\mathbf{e}}_{\parallel}$, $\hat{\mathbf{e}}_{\perp}$ are the horizontal
unit vectors along and normal to it, with $\hat{\mathbf{e}}_{\parallel}$ at
angle $\alpha$ from the $x$ axis. The ratio $\beta$ sets the curvature: the path
crosses a prescribed via-point
$\mathbf{p}_{\mathrm{via}}=\mathbf{p}_{\mathrm{m}}+\beta\ell\hat{\mathbf{e}}_{\perp}$
at mid-motion, which places the middle control point at
$2\mathbf{p}_{\mathrm{via}}-\mathbf{p}_{\mathrm{m}}$, and is a straight,
minimum-jerk motion for $\beta=0$. With a hold of duration $\Delta t$ before and after
the motion, a trajectory is uniquely defined by
$(\mathbf{p}_{\mathrm{m}},\alpha,\ell,\beta,T,\Delta t,z)$.

\subsection{Reference Sampling}
\label{sec:sampling}
We sample references to excite the motion dynamics and capture spatial
variations in the required corrections. With height and attitude fixed,
the references directly excite horizontal motion; $f_z$ and torque
corrections reflect coupling and position-dependent errors.
We draw $n=200$ parameter sets from a low-discrepancy Sobol sequence.
Varying the duration $T\in[0.45,0.75]$\,s changes the acceleration's
frequency content, while $\ell\in[4,12]$\,cm and
$\beta\in[-4/15,4/15]$ control its amplitude and shape;
$\beta=0$ in 40\% of the references.
We vary direction $\alpha\in[0,2\pi)$ and height $z\in[6.5,10]$\,cm,
shifting $\mathbf{p}_{\mathrm{m}}$ radially outward as far as possible
while keeping the entire path within a cylinder of radius 6\,cm.
Holds last $\Delta t\in[1,2]$\,s.
Stacking, for the six DoF, the lifted setpoints and their ILC
corrections up to convergence at $j=5$ into
$\mathbf r,\mathbf u_j\in\mathbb R^{6H}$ yields the dataset
$\mathcal D=\{(\mathbf r^{(i)},\mathbf u^{(i)}_1,\dots,\mathbf u^{(i)}_5)\}_{i=1}^{n}$
(Fig.~\ref{fig:workspace}).

\section{Feedforward Generation with Flow Matching}
\label{sec:fm}

\begin{figure*}[t]
  \centering
    \includegraphics[width=\textwidth, trim=0 0 0 0, clip]{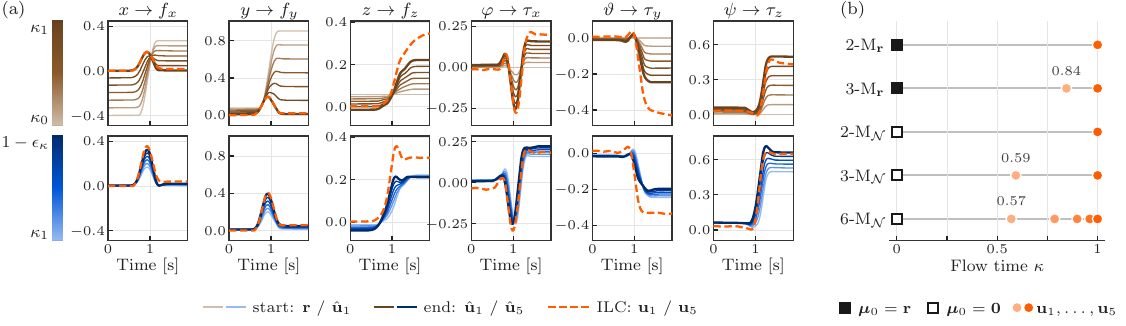}
    \vspace{-8mm}
  \caption{(a) Transport generated by 3-M$_{\mathbf r}$ for the test trajectory with median RMSE,
  in normalized coordinates. Each column pairs a setpoint coordinate with the
  corresponding wrench component. On $[\kappa_0,\kappa_1]$, the learned field
  carries the initial state $\mathbf x_0=\mathbf r$ (light brown) to the
  predicted first correction $\hat{\mathbf u}_1$ (dark brown), with the ILC
  $\mathbf u_1$ shown dashed. The same transport continues from the predicted $\hat{\mathbf u}_1$ (light blue) at
  $\kappa_1$ to $\hat{\mathbf u}_5$ (dark blue) at the
  inference stopping time $1-\epsilon_\kappa$, with the ILC $\mathbf u_5$ shown
  dashed. (b) Flow times of the source and of
  the retained ILC corrections in the five FM variants, averaged over the ten
  splits. Filled and open squares mark the source mean
  $\boldsymbol\mu_0=\mathbf r$ and $\boldsymbol\mu_0=\mathbf 0$, respectively.}
  \label{fig:transport}
  \vspace{-10pt}
\end{figure*}

To generate feedforward corrections online for new references without retraining
ILC on them, we learn the reference-to-correction
map using flow matching (FM)~\cite{lipman2023flow,liu2023flow}.
Each reference trajectory in the dataset is paired with its ILC
correction sequence. We therefore cast the problem as multi-marginal
FM (MMFM)~\cite{rohbeck2025modeling}, in which a single flow connects
the source distribution to the distribution of converged corrections,
optionally passing through intermediate correction densities.
Fig.~\ref{fig:transport} compares reference-centered and zero-mean
Gaussian sources. Two-marginal FM (2-M) retains only the converged
correction, three-marginal FM (3-M) also retains the first correction,
and six-marginal FM (6-M) retains all five.
Density notation is used throughout, in the generalized sense when necessary.

For fixed $H$, we model $\mathbf R\in\mathbb R^{6H}$ as the random
setpoint trajectory, with realization $\mathbf r$
and law $p_{\mathbf R}$ induced by the Sobol design of
Sec.~\ref{sec:sampling} through~\eqref{eq:reference}.
Motivated by the repeatable response under ILC feedforward
(Fig.~\ref{fig:ilc_tracking}), we model each correction as a
deterministic function of its reference for a fixed ILC initialization,
$\mathbf U_j=\mathcal T_j(\mathbf R)$.
Let $p_\kappa$ denote the law of the flow state $\mathbf X_\kappa$,
with ordered flow times $0=\kappa_0<\kappa_1<\cdots<\kappa_5=1$.
MMFM seeks a velocity field generating the probability path
$(p_\kappa)_{0\leq\kappa\leq1}$ from the source $p_{\kappa_0}$ to the
law of $\mathbf U_5$ through prescribed intermediate marginals,
here Gaussian-smoothed laws of the retained ILC corrections \eqref{eq:mmfm-conditional-density}.

We collect the retained corrections in
$\bar{\mathbf U}=(\mathbf U_j)_{j\in\mathcal S}\in\mathbb R^{6H|\mathcal S|}$,
where $\mathcal S=\{5\}$ for 2-M, $\{1,5\}$ for 3-M,
and $\{1,\ldots,5\}$ for 6-M.

\subsection{Source, Coupling and Guidance}
\label{sec:fm_coupling}

With $\sigma>0$ and $\mathbf Z\sim\mathcal N(\mathbf 0,\mathbf I)$
independent of $(\mathbf R,\bar{\mathbf U})$, the source is modeled as
\begin{equation}
\label{eq:fm_samples}
\mathbf X_0=\boldsymbol\mu_0(\mathbf R)+\sigma\mathbf Z,
\end{equation}
where $\boldsymbol\mu_0(\mathbf r)=\mathbf r$ for the
reference-centered source and $\boldsymbol\mu_0(\mathbf r)=\mathbf 0$
for the zero-mean source.
For the reference-centered source, the shared dependence on
$\mathbf R$ induces a data-dependent
coupling~\cite{albergo2024stochastic}.
For either source, the joint density of the source and retained
corrections is
\begin{equation}
\label{eq:mmfm-joint-law}
\begin{aligned}
\pi(\mathbf x_0,\bar{\mathbf u})
&=
\int p_0(\mathbf x_0\mid\mathbf r)\,
q(\bar{\mathbf u}\mid\mathbf r)\,
p_{\mathbf R}(\mathbf r)\,d\mathbf r,\\
q(\bar{\mathbf u}\mid\mathbf r)
&=
\prod_{j\in\mathcal S}
\delta\!\left(\mathbf u_j-\mathcal T_j(\mathbf r)\right),
\end{aligned}
\end{equation}
where $\delta$ denotes the Dirac delta and
$p_0(\mathbf x_0\mid\mathbf r)
=\mathcal N(\mathbf x_0;\boldsymbol\mu_0(\mathbf r),\sigma^2\mathbf I)$
is the source density.
For the zero-mean source, $p_0(\mathbf x_0\mid\mathbf r)=p_0(\mathbf x_0)$,
so the coupling factorizes as
$\pi(\mathbf x_0,\bar{\mathbf u})
=p_0(\mathbf x_0)\,q(\bar{\mathbf u})$.

In both cases, the velocity estimate
$\mathbf v_\kappa^\theta(\mathbf x\mid\mathbf r)$ receives the reference
as a fixed input throughout the flow.
Without guidance, the marginal field averages target velocities from different
references where their path distributions overlap at the same state
and flow time; matching unconditional marginals alone does not guarantee
reference--correction pairing.
All subsequent quantities are conditioned on $\mathbf R=\mathbf r$.

\subsection{Probability Path Design}

We condition on the retained corrections $\bar{\mathbf U}$ while leaving the source
sample $\mathbf X_0$ random.
All variants use the conditional flow
\begin{equation}
\label{eq:mmfm-conditional-flow}
\Psi_\kappa(\mathbf x_0\mid\bar{\mathbf u},\mathbf r)
=
\boldsymbol\mu_\kappa(\bar{\mathbf u},\mathbf r)
+(1-\kappa)
\bigl(\mathbf x_0-\boldsymbol\mu_0(\mathbf r)\bigr),
\end{equation}
with a piecewise-linear mean interpolating
$(0,\boldsymbol\mu_0(\mathbf r))$ and $(\kappa_j,\mathbf u_j)$,
$j\in\mathcal S$, with $\kappa_5=1$.
For 2-M, this reduces to
$\boldsymbol\mu_\kappa=(1-\kappa)\boldsymbol\mu_0(\mathbf r)+\kappa\mathbf u_5$.
We use linear interpolation rather than the cubic-spline mean
of~\cite{rohbeck2025modeling} to obtain constant samplewise velocity
targets within each segment.
For all variants, segment durations in flow time are proportional to the
training-average RMS distances between their endpoint means, so that all mean
segments have the same average RMS speed.

\begin{algorithm}[t]
\caption{Training and inference}
\label{alg:fm}
\begin{algorithmic}
\Statex \textbf{Training} on normalized $\mathcal D_{\mathrm{tr}}$
\For{each epoch and mini-batch}
  \State Draw $(\mathbf r,\bar{\mathbf u})\sim\mathcal D_{\mathrm{tr}}$,
  $\kappa\sim\mathcal U(0,1)$, $\mathbf z\sim\mathcal N(\mathbf 0,\mathbf I)$
  \State $\mathbf x_\kappa\gets\boldsymbol\mu_\kappa+(1-\kappa)\sigma\mathbf z$;
  update $\theta$ with \eqref{eq:mmfm-loss}
\EndFor
\State \Return weights $\theta$ with the lowest validation RMSE
\Statex
\Statex \textbf{Inference} on normalized inputs
\State $\mathbf x\gets\boldsymbol\mu_0(\mathbf r)$
\State Integrate $\dot{\mathbf x}=\mathbf v^\theta_\kappa(\mathbf x\mid\mathbf r)$
from $0$ to $1-\epsilon_\kappa$ with Euler
\State \Return $\mathbf x$ in physical correction units
\end{algorithmic}
\end{algorithm}

For $\kappa<1$, pushing the conditional source through
\eqref{eq:mmfm-conditional-flow} yields the Gaussian conditional path
\begin{equation}
\label{eq:mmfm-conditional-density}
p_\kappa(\mathbf x\mid\bar{\mathbf u},\mathbf r)
=
\mathcal N\!\left(
\mathbf x;\boldsymbol\mu_\kappa,
(1-\kappa)^2\sigma^2\mathbf I
\right).
\end{equation}
The training path satisfies
$\mathbb E[\mathbf X_{\kappa_j}\mid\mathbf R=\mathbf r]
=\mathcal T_j(\mathbf r)$, $j\in\mathcal S$.
As $\kappa\to1$, the noise $(1-\kappa)\sigma$ vanishes and the
conditional law converges to $\delta(\mathbf x-\mathbf u_5)$.

The conditional field generating
\eqref{eq:mmfm-conditional-density} is
$\dot{\boldsymbol\mu}_\kappa
-(\mathbf x-\boldsymbol\mu_\kappa)/(1-\kappa)$;
at
$\mathbf X_\kappa
=\boldsymbol\mu_\kappa+(1-\kappa)\sigma\mathbf Z$,
it gives the analytic regression target
$\dot{\boldsymbol\mu}_\kappa-\sigma\mathbf Z$~\cite{lipman2023flow}.

Since these Gaussian paths are positive for $\kappa<1$, Proposition~1
of~\cite{rohbeck2025modeling} applies: under the usual integrability
assumptions, the objective built from conditional velocities equals the FM
objective on the same marginal path.

All variants minimize
\begin{equation}
\label{eq:mmfm-loss}
\mathcal L(\theta)
=
\mathbb E_{\kappa,\mathbf R,\bar{\mathbf U},\mathbf Z}\!\left[
\left\|
\mathbf v_\kappa^\theta(\mathbf X_\kappa\mid\mathbf R)
-\bigl(\dot{\boldsymbol\mu}_\kappa-\sigma\mathbf Z\bigr)
\right\|_2^2
\right].
\end{equation}
The expectation is over paired training data, independently sampled
$\kappa\sim\mathcal U(0,1)$ and
$\mathbf Z\sim\mathcal N(\mathbf 0,\mathbf I)$.

\subsection{Training and Inference}
\label{sec:training}

The dataset $\mathcal D$ is split at the trajectory level into
140 training trajectories ($\mathcal D_{\mathrm{tr}}$),
30 validation trajectories and 30 test trajectories by iterative
stratification~\cite{sechidis2011stratification}.
To normalize the data, we fit separate channelwise affine transformations
that map the training ranges of the references and converged corrections to $[-1,1]$.
The corrections $\mathbf u_1, \dots, \mathbf u_4$ use the same transformation as
$\mathbf u_5$.
The noise scale $\sigma$ and prediction error metrics are expressed
in these normalized coordinates.

We select $\sigma=0.15$ for 2-M$_{\mathbf r}$ and 3-M$_{\mathbf r}$
(Sec.~\ref{sec:results}).
For 2-M$_{\mathcal N}$, 3-M$_{\mathcal N}$, and 6-M$_{\mathcal N}$ we use $\sigma=0.16$,
the empirical standard deviation of the normalized converged corrections.
The field $\mathbf v_\kappa^\theta(\mathbf x\mid\mathbf r)$ is
parameterized by a fully convolutional 1D U-Net~\cite{chi2023diffusion} with 0.78\,M parameters
(widths 32--64--128, kernel size 5),
which receives the concatenated input
$\boldsymbol\xi=[\mathbf x^\top\;\mathbf r^\top]^\top\in\mathbb R^{12H}$,
with $\kappa$ injected through FiLM layers.
All variants use the same architecture and training settings.

As detailed in Algorithm~\ref{alg:fm}, training resamples source noise,
whereas deterministic inference starts from its mean.
Since the ideal guided field on the final segment is
$(\mathcal T_5(\mathbf r)-\mathbf x)/(1-\kappa)$, we stop at $1-\epsilon_\kappa$, with
$\epsilon_\kappa=0.005$, and use four forward Euler steps over the full path,
uniform in $\kappa$ for 2-M. As the target velocity changes direction from one
segment to the next, the multi-marginal variants include $\kappa_1$ as a step
endpoint: the steps are allocated between $[0,\kappa_1]$ and
$[\kappa_1,1-\epsilon_\kappa]$ in proportion to their spans in $-\log(1-\kappa)$,
accounting for the increasing gain $1/(1-\kappa)$, and are uniform in $\kappa$
within each interval. This gives one step before $\kappa_1$ and three after it;
for 6-M, the flow times $\kappa_2,\dots,\kappa_4$ fall within steps.

\section{Results}
\label{sec:results}
We first compare the predicted feedforward of the FM variants with an equivalent
nonlinear regression baseline (H2) and with each other (H3), and then evaluate the
generated feedforward in closed loop on test trajectories (H1).

\subsection{Prediction Benchmark}
Flow matching predicts the converged feedforward more accurately than a
deterministic nonlinear regression trained on the same data (Table~\ref{tab:results}),
which supports H2. To ensure a fair comparison, we use
the same U-Net architecture (Sec.~\ref{sec:training}), data splits,
preprocessing, initial weights, optimizer, model selection procedure, and
evaluation metrics for both methods. The regression predicts $\mathbf u_5$ in
one forward pass with $\kappa=0$ and input
$\boldsymbol\xi=[\mathbf r^\top\,\mathbf r^\top]^\top$. This input and
$[\mathbf 0^\top\,\mathbf r^\top]^\top$ give the regression the same
representational capacity, so a single baseline serves both FM sources.
Regressing the residual $\mathbf u_5-\mathbf r$ yields the same test RMSE
as regressing $\mathbf u_5$ directly.

\begin{table}[h]
\caption{Test RMSE of the predicted feedforward ($\times10^{-2}$, normalized
coordinates), mean over ten splits. All: RMSE over all six wrench components,
$\pm$ std across splits. $\Delta$: change in all relative to Reg.}
  \label{tab:results}
  \centering
  \footnotesize
  \setlength{\tabcolsep}{3pt}
  \renewcommand{\arraystretch}{1.15}
  \begin{tabular}{lrrrrrrrr}
    \hline
    & $f_x$ & $f_y$ & $f_z$ & $\tau_x$ & $\tau_y$ & $\tau_z$ & all & $\Delta$ \\
    \hline
    Reg. & 2.64 & 2.37 & 8.81 & 5.93 & 5.80 & 6.50 & 6.40\,{\scriptsize$\pm$0.65} & -- \\
    \hline
    2-M$_{\mathbf{r}}$  & 1.79 & 1.80 & 7.99 & 5.64 & 5.40 & 6.53 & 5.98\,{\scriptsize$\pm$0.58} & $-7\%$ \\
    2-M$_{\mathcal{N}}$ & 1.36 & 1.76 & 7.10 & 5.44 & 4.85 & 6.11 & \textbf{5.53}\,{\scriptsize$\pm$0.43} & $\bm{-14\%}$ \\
    3-M$_{\mathbf{r}}$  & 4.32 & 4.48 & 10.14 & 6.32 & 5.35 & 6.53 & 7.21\,{\scriptsize$\pm$0.74} & $+13\%$ \\
    3-M$_{\mathcal{N}}$ & 1.60 & 1.94 & 7.70 & 5.97 & 5.12 & 6.32 & 5.85\,{\scriptsize$\pm$0.55} & $-9\%$ \\
    6-M$_{\mathcal{N}}$ & 2.03 & 2.28 & 8.09 & 6.06 & 5.32 & 6.85 & 6.12\,{\scriptsize$\pm$0.53} & $-4\%$ \\
    \hline
  \end{tabular}
  \vspace{-10pt}
\end{table}

Table~\ref{tab:results} reports the test RMSE with the inference of
Algorithm~\ref{alg:fm}. From the reference alone, 2-M$_{\mathcal N}$ is the
most accurate variant on every component and lowers the overall RMSE
relative to regression by 14\%, on all ten splits. Relative to regression,
the error decreases by 49\% on $f_x$ and 26\% on $f_y$, where the reference
carries the setpoint acceleration that dominates the correction, but only by 6--19\% on $f_z$ and the torques.
As only $f_x$ and $f_y$ are persistently excited (Sec.~\ref{sec:sampling}),
this likely explains the larger errors on $f_z$ and the torques. With either path, the zero-mean source is more accurate than the
reference-centered one, by 7\% for 2-M and 19\% for 3-M, possibly because it
shortens the transport: the converged corrections lie at an RMS distance of
0.16 from zero and of 0.42 from the reference. 

\textit{Role of the source noise.} Over $\sigma\in\{0\}\cup\{0.025,\dots,6.4\}$
(geometric grid, 20 RK4 steps), the test RMSE of 2-M$_{\mathbf r}$ follows a
U-shaped trend with a broad plateau over $\sigma\in[0.1,1.6]$, 21\% below
zero noise and 35\% below $\sigma=6.4$. Noise above $\sigma=0.2$ introduces
high-frequency ripple, and validation selects the ripple-free $\sigma=0.15$.
The source noise thus regularizes training~\cite{bishop1995training}; whether
the gain over regression stems from the transport or from this
regularization remains to be investigated.

\textit{Intermediate corrections.} Retaining the first correction does not
improve prediction, so H3 is not supported: 3-M is
less accurate than 2-M with either source, by 21\% with the
reference-centered source, on all ten splits, and by a non significant 6\% with the zero-mean one. Retaining all corrections,
$\mathcal S=\{1,\dots,5\}$, does not help either: 6-M$_{\mathcal N}$ is 11\%
less accurate than 2-M$_{\mathcal N}$, on all ten splits, and 5\% less
accurate than 3-M$_{\mathcal N}$. As ILC converges geometrically, the
refinements beyond $\mathbf u_1$ are smaller than the prediction error of the
flow, and the length-based flow times compress them into the last 21\% of
the transport (Fig.~\ref{fig:transport}b).
This loss of accuracy is not an artifact of the coarse integration: with 20 RK4 steps,
3-M$_{\mathcal N}$ and 6-M$_{\mathcal N}$ remain 5\% and 9\% less accurate than
2-M$_{\mathcal N}$, and denser flow-time sampling before or after $\kappa_1$ did not
improve accuracy either.

\subsection{Tracking}

\begin{figure}[h]
  \centering
    \includegraphics[width=\columnwidth, trim=0 14 0 2, clip]{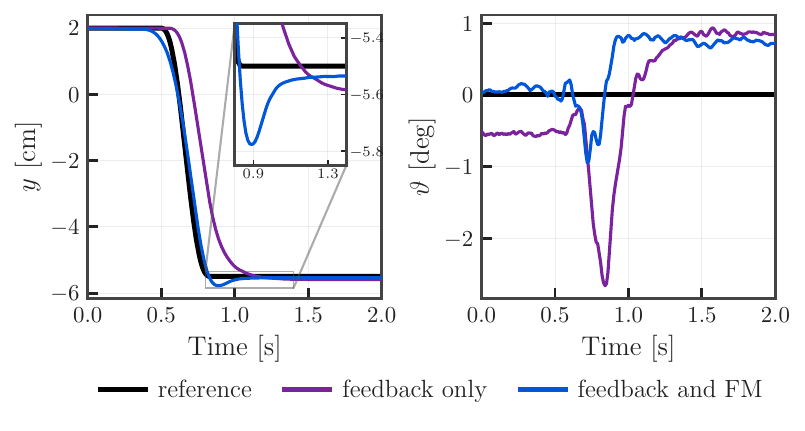}
    \vspace{-7mm}
  \caption{Tracking on the levitation platform with feedback only and with
  2-M$_{\mathbf r}$ on an unseen trajectory (0.35\,s motion, 22\% shorter than
  the shortest in the dataset). Whole-trajectory RMSE decreases from 7.39 to
  1.44\,mm in $y$ ($-81\%$) and from 0.78 to 0.52\,deg in pitch ($-33\%$). FM
  removes the lag in $y$ but leaves a residual pitch offset.}
  \label{fig:tracking_time}
\end{figure}

\begin{figure}[t]
\vspace{-2.5mm}
  \centering
  \includegraphics[width=\columnwidth, trim=0 12 0 0, clip]{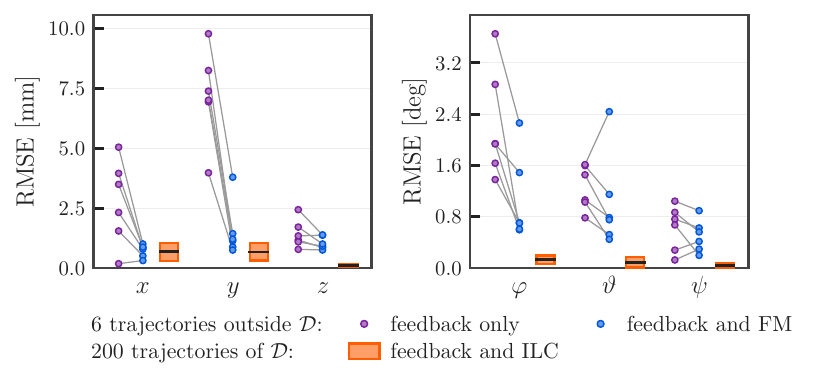}
  \vspace{-6mm}
  \caption{Tracking RMSE per DoF, with feedback only and with the
  2-M$_{\mathbf{r}}$ feedforward, on the same six trajectories outside of
  $\mathcal{D}$: each pair of connected dots is one trajectory. The boxes
  report the tracking RMSE with converged ILC feedforward on the 200
  trajectories of $\mathcal{D}$ (mean $\pm$ standard deviation).}
  \label{fig:tracking}
    \vspace{-12pt}
\end{figure}

FM generates the feedforward of an entire trajectory in a single evaluation
of the reference-to-correction map, before execution. With four Euler steps,
inference takes 3.4\,ms on average and at most 6.4\,ms on an RTX~4060 GPU,
below the 10\,ms feedforward sampling period.

Six consecutive point-to-point trajectories, designed as in
Sec.~\ref{sec:trajectory} but not contained in the dataset $\mathcal D$, are executed
first with feedback only and then with the feedforward of the
2-M$_{\mathbf r}$ model (Figs.~\ref{fig:tracking_time} and~\ref{fig:tracking});
three of them have shorter motions (0.35--0.42\,s) than any trajectory in the
dataset (0.45--0.75\,s). Relative to feedback alone, FM lowers the mean
tracking RMSE in every DoF and the RMSE in 31 of the 36 trajectory--DoF
pairs. Averaged over the axes, the RMSE decreases from 3.8 to 1.1\,mm in
position and from 1.4 to 0.9\,deg in orientation. H1 is supported in the
horizontal plane: the RMSE decreases from 2.8 to 0.7\,mm in $x$, the level of
converged ILC on the dataset, and from 7.2 to 1.5\,mm in $y$. In $z$ and the
rotations, the reduction is 19--53\% and the error remains about an order of
magnitude above ILC, consistent with the lower prediction accuracy on
$f_z$ and the torques (Table~\ref{tab:results}).

\section{Conclusion}
In this work, we present a flow-matching framework that learns the converged ILC
feedforward from 140 references and generates it for new references in real time.
Relative to a nonlinear regression with the same U-Net structure, FM lowers the
horizontal-force prediction RMSE by 37\% on average (H2); in magnetic levitation experiments, the
generated feedforward reduces mean position tracking RMSE from 3.8 to 1.1~mm on new
trajectories relative to feedback alone. Neither starting generation from the reference
nor including intermediate corrections during training (H3) improves prediction
accuracy. In Stage~2, we will test H1 in closed loop with the most accurate FM variant, currently
2-M$_{\mathcal N}$, against ILC converged on the same held-out trajectories, including
trajectories farther from the training data. For H2, we will compare FM with a
regression trained with matched input noise, to separate the effect of the transport
from that of the noise. We will also extend the dataset with references that excite
vertical translation and rotation.
\section*{Acknowledgments}
The authors would like to thank the Max Planck ETH Center for Learning Systems, the Swiss National Science Foundation, and the German Research Foundation for the financial support. Additionally, the authors utilized ChatGPT and Claude for sentence restructuring
to improve the readability of the manuscript.
 
\bibliographystyle{plainnat}
\bibliography{references}

\end{document}